\pdfoutput=1
\documentclass{article}

\usepackage[final]{neurips_2026}
\makeatletter
\renewcommand{\@noticestring}{RoboSynChallenge 2026}
\makeatother
\usepackage[T1]{fontenc}
\usepackage{booktabs}
\usepackage{graphicx}
\usepackage[hidelinks]{hyperref}

\usepackage[utf8]{inputenc}
\usepackage{url}
\usepackage{amsmath,amssymb}
\usepackage{tikz}
\usetikzlibrary{arrows.meta}
\usepackage{microtype}
\usepackage{enumitem}

\title{Failure-Driven Flywheel}

\author{%
  Heliang Pu\textsuperscript{1,2} \quad Yeyi Chen\textsuperscript{3} \quad Yunpeng Xiong\textsuperscript{1} \quad Hao Yin\textsuperscript{1} \\
  \textbf{Dong Huang\textsuperscript{1}} \quad \textbf{Cheng Wang\textsuperscript{1}} \quad \textbf{Limeng Wang\textsuperscript{1,*}} \quad \textbf{Cheng Chi\textsuperscript{4,*}} \\
  \textsuperscript{1}FMC3 Robotic Service GmbH \quad \textsuperscript{2}East China Normal University \\
  \textsuperscript{3}Shanghai Jiao Tong University \quad \textsuperscript{4}Renmin University of China
}

\begin{document}
\maketitle

\begin{abstract}
A policy trained on synthetic demonstrations can fail at tasks the scripted expert completes, and one that succeeds in simulation can fail on the real robot. We trace such failures to three layers: the data the policy learns from, how it is trained, and how its actions are executed. Our entry (\texttt{fmc3-no1}) to RoboSynChallenge 2026 is a failure-driven flywheel: each turn evaluates the policy in the target environment, diagnoses its failures with LLM assistance, and revises the earliest layer that can remove them. In the data layer it widens scene ranges, makes experts closed-loop, adds recoveries from injected errors that are masked in training, and aligns the simulator to real robot data with GPT-6 Astra and Fable 5.2. In the representation layer training moves toward the target in three stages (ten-task pre-training on about 16,000 aligned synthetic demonstrations, co-training with real robot data, per-task fine-tuning). In the execution layer it smooths action chunks and adds observation-only rules. The same flywheel serves both rounds and two policy families: a vision-language-action model in held-out simulation and a world action model on the real robot. Across seven tasks under 1.6$\times$ wider scene ranges, the submitted policies achieve 77.1\% mean success versus 46.7\% for the pre-widening baselines. Our entry ranked first in both official evaluations on ten bimanual tasks: held-out simulation (score 69.3, 80.8\% success) and the real-robot final (156 of 200 trials, 78.0\%).\looseness=-1
\end{abstract}

\begin{center}
\small
\textsuperscript{*}Corresponding authors: \texttt{wang.limeng@fmc3-robotics.ai}, \texttt{chengchi@ruc.edu.cn} \\
Code: \url{https://github.com/heliang-pu/RoboSynChallenge-fmc3-no1-paper} \\
Models: \url{https://huggingface.co/puheliang/RoboSynChallenge-fmc3-no1-paper}
\end{center}

\section{Introduction}
RoboSynChallenge studies whether synthesized manipulation experience improves generalization when physical demonstrations are scarce \citep{robosynchallenge}. Demonstrations are commonly synthesized in simulation when real-world data are costly \citep{tobin2017domain}: a scripted expert reads the ground-truth state, and its successful trajectories serve as training data. RoboSynChallenge 2026 evaluates this approach on ten bimanual tasks on a 14-DoF CobotMagic platform, first in held-out simulation and then on the organizers' real robot, with 60 episodes of real robot data per task.

\begin{figure}[t]
  \centering
  \includegraphics[width=0.67\textwidth]{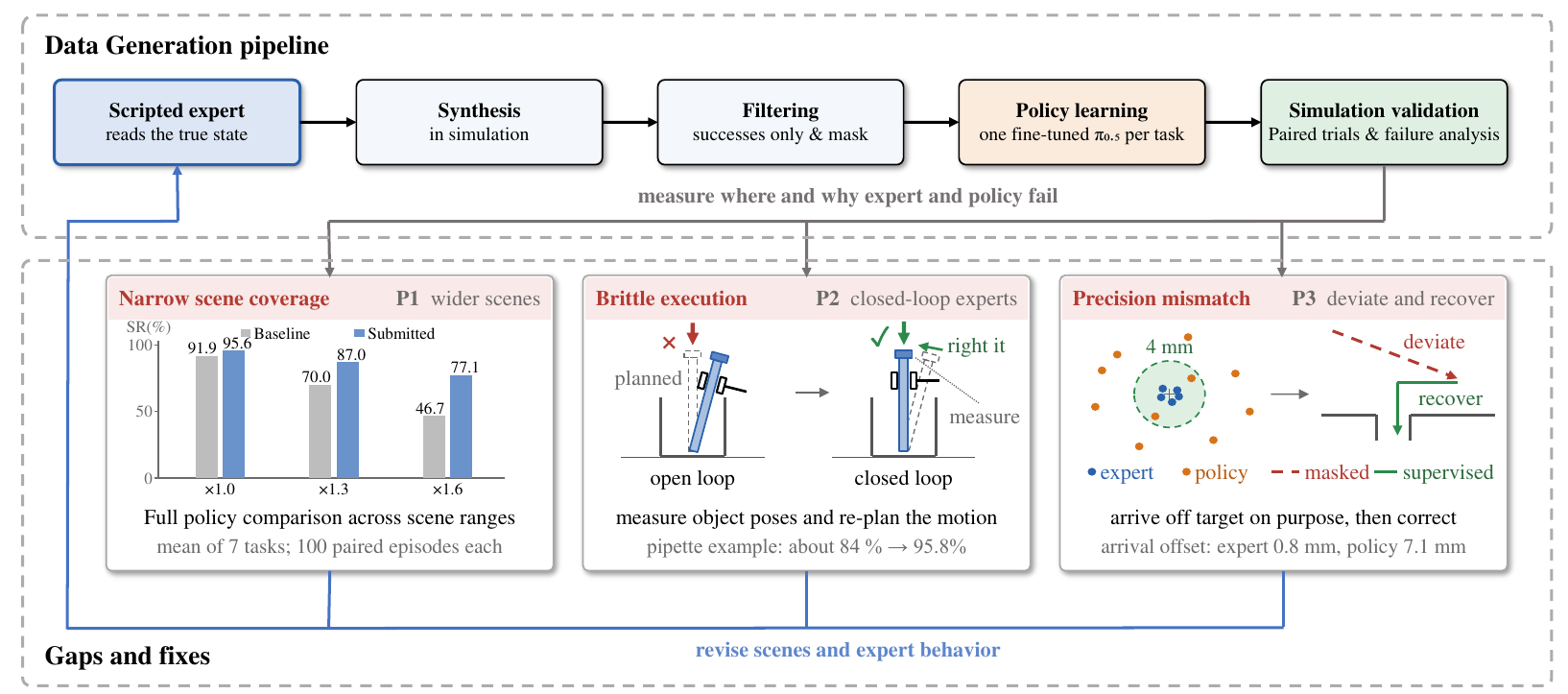}
  \caption{The failure-driven flywheel in the simulation round. Top: the pipeline. Bottom: Gaps 1--3 and the change made for each (P1--P3); P1 compares baselines and submitted policies on matched seeds (A100) and includes training and data changes beyond widening.}
  \label{fig:overview}
\end{figure}

Such data limit the policy in ways that the expert's own success rate does not reveal, and a policy that succeeds in simulation can fail on the real robot. These failures arise in three layers: the \emph{data} differ from what the policy meets at deployment; the \emph{representation} learned from them is still far from the target; and the \emph{execution} of its actions shows failure modes that training does not remove. The \emph{failure-driven flywheel} keeps the policy architecture fixed and repeats one loop (the feedback arrows in Figure~\ref{fig:overview}): (i) the current checkpoint is evaluated in the target environment; (ii) an LLM diagnoses where and why episodes fail; (iii) the failure is attributed to the earliest layer that can remove it, which is then revised; (iv) data are re-synthesized and training continues; (v) a paired evaluation on the same machine and seeds decides whether the new checkpoint is kept (Table~\ref{tab:matrix}).

In the simulation round the target is held-out simulation and the policy is one fine-tuned vision-language-action model per task; Claude Opus 5.5 reads the step logs of the failed episodes and revises the expert code, and training continues for about one epoch per round. In the real-robot round the same loop is applied with the real robot as the target and a world action model as the policy. In the data layer the diagnoses point to four gaps:
\begin{itemize}[leftmargin=1.5em, itemsep=1pt, topsep=1pt]
  \item \textbf{Gap 1: Narrow scene coverage.} At 1.6$\times$ the public scene ranges, the mean success of policies trained without widened data falls from 91.9\% to 46.7\%.
  \item \textbf{Gap 2: Brittle open-loop execution.} When an object shifts during a grasp or a hand-over, an open-loop expert can miss its target (the official expert completes 42/200 seeds on tube docking).
  \item \textbf{Gap 3: Precision mismatch.} In tube insertion, the expert arrives with a median offset of 0.8\,mm and the policy with about 7.1\,mm, so the demonstrations contain few states to recover from.
  \item \textbf{Gap 4: Simulator--real difference.} The official simulator's assets differ substantially from the real objects in shape and size, and some buttons cannot be pressed at all; the wrist cameras are also mounted differently, and changing only this mount lowers \texttt{items\_handover} from 20/20 to 1/20.
\end{itemize}
The other two layers follow the same loop: training on synthetic data alone leaves the policy far from the real robot, so training approaches the target in stages (\emph{representation}), and failure modes that survive training are handled by rules at \emph{execution}. The flywheel is thus the same for two targets and two policy families.

\begin{table}[t]
  \centering
  \caption{The three layers of the flywheel and what each round revised in them.}
  \label{tab:matrix}
  \footnotesize
  \setlength{\tabcolsep}{3.5pt}
  \begin{tabular}{@{}lll@{}}
    \toprule
    Layer & Simulation round (target: held-out simulation) & Real-robot round (target: real robot) \\
    \midrule
    Data (Gaps 1--4) & Wider scenes; closed-loop experts; masked deviations & Simulator aligned to real robot data \\
    Representation & Per-task fine-tuning, about one epoch per loop round & Three-stage training; state dropout \\
    Execution & Execution horizon chosen per task & Smoothing; clamp, squeeze and stall rules \\
    \bottomrule
  \end{tabular}
\end{table}

\paragraph{Related work.}
Synthetic demonstrations come from scripted experts under domain randomization \citep{tobin2017domain, robosynchallenge} or from a few human demonstrations adapted to new scenes \citep{mandlekar2023mimicgen, jiang2025dexmimicgen}, and co-training with real robot data improves real-robot policies \citep{maddukuri2025sim}; we revise all three layers from failures. DAgger \citep{ross2011reduction} relabels visited states, DART \citep{laskey2017dart} injects noise into the expert's actions, and JUICER \citep{ankile2024juicer}, IntervenGen \citep{hoque2024intervengen} and FailSafe \citep{lin2025failsafe} synthesize corrections around bottleneck states. Unlike these, we size the deviations by the policy's measured error against the tolerance and assess approach accuracy and recovery separately.

\section{Training Data and Policy}
Both rounds follow the three layers: data, training (representation) and deployment (execution).

\subsection{Simulation round}
\paragraph{Data.}
All training data of the simulation round are synthetic (Table~\ref{tab:data}, 31,256 trajectories), generated in the organizers' simulator (EmbodiChain v0.2.4.post1) by the organizers' scripted experts and by our rewritten experts. Three changes address the gaps:
\begin{itemize}[leftmargin=1.5em, itemsep=1pt, topsep=1pt]
  \item \emph{Wider scenes (Gap 1).} For eight tasks we generated trajectories under wider ranges (Table~\ref{tab:data}): object placement $\times$1.6, initial arm pose $\times$2.0, 300 materials and lighting textures, and a top-camera jitter of $\pm$4\,cm and $\pm$0.26\,rad.
  \item \emph{Closed-loop experts (Gap 2).} For four tasks the official expert executes precomputed motions open loop. We rewrote three of them to measure the held object's pose and re-plan the remaining motion: \texttt{item\_assembly} re-plans in the tube frame (completions 42/200 $\rightarrow$ 199/200), \texttt{manipulate\_pipette} rights a tilt above $2^\circ$ before pressing at the measured button pose (about 84\% $\rightarrow$ 46/48), and \texttt{sample\_loading} realigns after contact (51/196 $\rightarrow$ 154/160). For \texttt{items\_handover} we moved the hand-over pose and shortened free-space motions (124/201 $\rightarrow$ 189/201).
  \item \emph{Masked deliberate deviations (Gap 3).} Where the policy's error exceeds the task tolerance, the expert deviates on purpose by a comparable amount (3--13\,mm) and then corrects from the measured state. Let $\mathcal{I}_{\text{dev}} = [t_s, t_e)$ be the segment in which the expert moves toward the perturbed target. So that the policy does not learn this deviation, the loss is masked:
  \begin{equation}
    \mathcal{L}(\theta) = \mathbb{E}_{(o_t, a_{t:t+H}) \sim \mathcal{D}} \left[ m_t \cdot \ell\left( \pi_\theta(o_t), a_{t:t+H} \right) \right], \quad m_t = \mathbb{I}\left( [t, t+k) \cap \mathcal{I}_{\text{dev}} = \emptyset \right),
    \label{eq:mask}
  \end{equation}
  where $\ell$ is the flow-matching loss, $H=50$ the chunk length, $h$ the number of executed steps and $h \le k \le H$. With $k=h$, a sample is masked if any of its first $h$ target actions overlaps the deviation; with $k=H$, also if the deviation lies only in the unexecuted tail of the chunk.
\end{itemize}

\paragraph{Training.}
Each task has its own fully fine-tuned $\pi_{0.5}$ (openpi, JAX \citep{pi2025pi05, pi2025openpi}), which maps a task instruction, three RGB images (one overhead and two wrist cameras, 224$\times$224) and the 14-D joint state to 50-step action chunks by flow matching; the first $h$ steps are executed (Table~\ref{tab:data}). Base training from the openpi base weights runs for 2--15 epochs on 2--8 A100 GPUs (cosine LR $2.5\times 10^{-5} \rightarrow 2.5\times 10^{-6}$, batch 64--512, EMA 0.99). Each round of the loop continues from the EMA weights for $\sim$1 epoch at an LR of $3.5\text{--}7.0\times 10^{-6}$ with $2\times$ oversampling of new data.

\paragraph{Deployment.}
Action chunks execute synchronously with per-task horizon $h$; fused Triton kernels \citep{ma2025running} speed up inference by 1.87$\times$.

\begin{table}[t]
  \centering
  \caption{Training data of the ten submitted simulation-round policies (trajectories). Expert: the organizers' or our rewritten one ($\dagger$: with deliberate deviations and chunk masking, Eq.~\ref{eq:mask}). Public, Widened: scene ranges. Failure seeds: successes of a faster expert on seeds where an earlier checkpoint failed. $h$: executed steps per 50-step chunk.}
  \label{tab:data}
  \footnotesize
  \begin{tabular}{@{}llrrrrr@{}}
    \toprule
    Task & Expert & Public & Widened & Failure seeds & Total traj. & Horizon $h$ \\
    \midrule
    Table rearrangement   & Official     & 2,000  & 1,000 & --  & 3,000  & 30 \\
    Click-bell            & Official     & 2,000  & 1,000 & --  & 3,000  & 10 \\
    Water pouring         & Official     & 1,976  & 1,000 & --  & 2,976  & 50 \\
    Handle basket         & Official     & 1,500  & 1,252 & 135 & 2,887  & 30 \\
    Items hand-over       & Rewritten    & 3,902  & 321   & --  & 4,223  & 30 \\
    Drawer open-and-place & Official     & 2,000  & 1,303 & 159 & 3,462  & 50 \\
    Mixer operating       & Official     & 2,000  & 1,302 & 148 & 3,450  & 30 \\
    Item assembly         & Rewritten    & 2,000  & --    & --  & 2,000  & 30 \\
    Manipulate pipette    & Rewritten $\dagger$ & 2,040  & --    & --  & 2,040  & 10 \\
    Sample loading        & Rewritten $\dagger$ & 3,158  & 1,060 & --  & 4,218  & 10 \\
    \midrule
    \textbf{Total / Mean} & 6 Off. / 4 Rew. & \textbf{22,576} & \textbf{8,238} & \textbf{442} & \textbf{31,256} & \textbf{28.0} \\
    \bottomrule
  \end{tabular}
\end{table}

\subsection{Real-robot round}
\begin{figure}[t]
  \centering\footnotesize
  \setlength{\tabcolsep}{2pt}
  \newcommand{\rs}[1]{\includegraphics[width=0.115\linewidth]{figs/#1.jpg}}
  \newcommand{\rl}[1]{\rotatebox{90}{\parbox{1.25cm}{\centering #1}}}
  \begin{tabular}{@{}ccccc@{}}
     & (a) left wrist, start & (b) right wrist, start & (c) docking tube & (d) pipette, press \\
    \rl{official\par simulator} & \rs{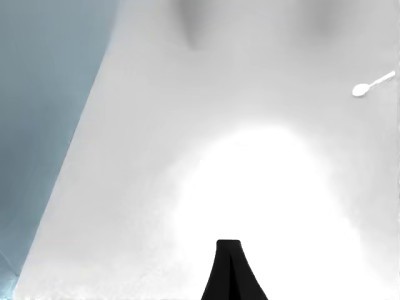} & \rs{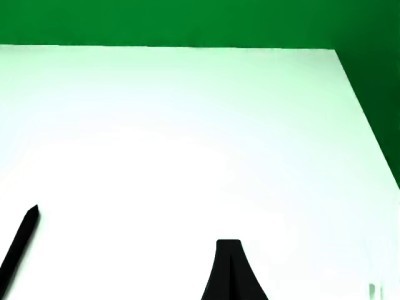} & \rs{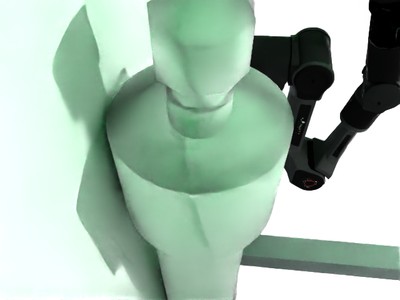} & \rs{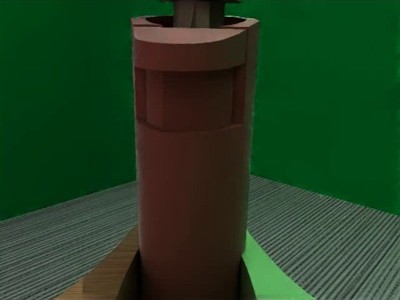} \\
    \rl{aligned\par simulator} & \rs{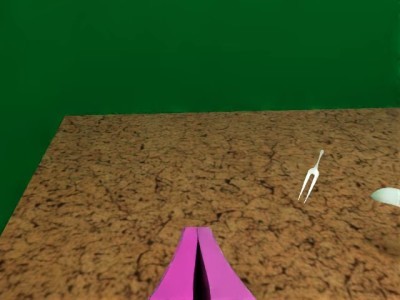} & \rs{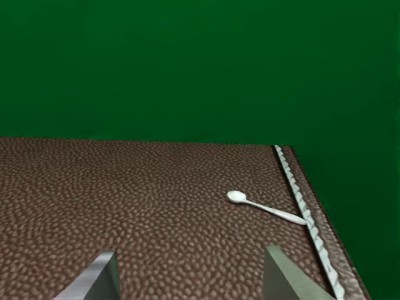} & \rs{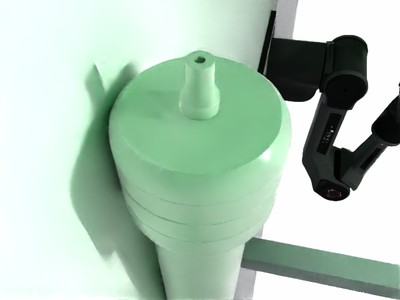} & \rs{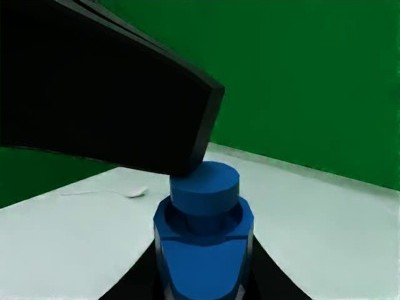} \\
    \rl{real robot\par data} & \rs{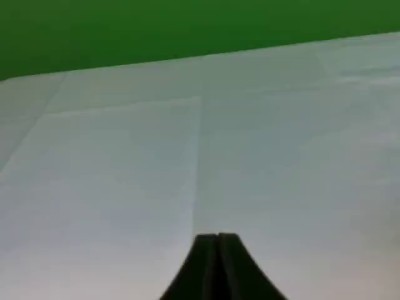} & \rs{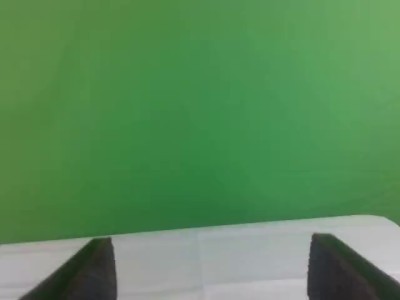} & \rs{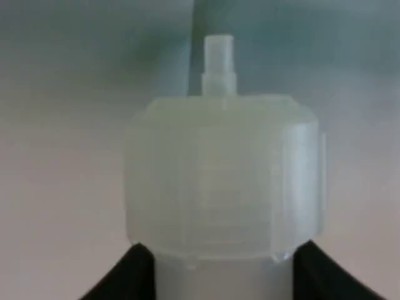} & \rs{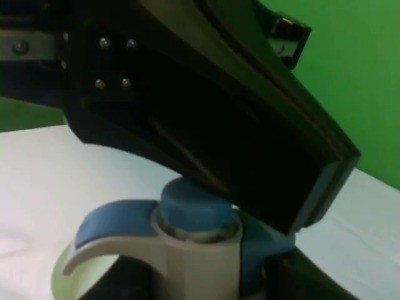} \\
  \end{tabular}
  \caption{Real-to-sim alignment: official simulator, aligned simulator (source of this round's synthetic data) and real robot data. (a, b) Click-bell and Items hand-over; (c) shape only.}
  \label{fig:real2sim}
\end{figure}

The real-robot round keeps the loop and the three layers and differs in two respects: the target is no longer the simulator that generates the data, so the simulator itself is aligned to real robot data (Figure~\ref{fig:real2sim}); and real robot data are available, so training approaches the target in three stages.

\paragraph{Data.}
Training in this round combines real robot data (10\,Hz) with $\sim$16,000 synthetic trajectories, all generated in our aligned simulator. \emph{Observation:} the official simulator's wrist-camera mount differs from the real robot, so we rebuilt the cameras at the real mount (7.2\,cm, 20$^\circ$) with calibrated intrinsics and bracket meshes (Section~\ref{sec:ablation}). With GPT-6 Astra and Fable 5.2 we compared the simulator with real robot data (camera views, arm trajectories) and revised arm parameters, object assets (e.g., docking-tube shape, a pressable mixer switch) and placement ranges. \emph{Coverage:} the aligned demonstrations are synthesized at 10\,Hz, half within the official placement ranges, half within the real ones. \emph{Behavior:} part of them reproduce and correct a real policy's errors (missed grasps, misplacements, tilted insertions), with only the correction supervised (Eq.~\ref{eq:mask}). As the base model was pre-trained without static frames, static tails (change $\le 2\times 10^{-3}$ per frame) and pauses are cut.

\begin{figure}[!h]
  \centering
  \includegraphics{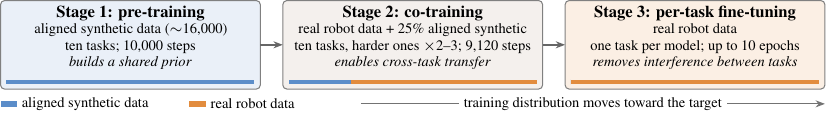}
  \caption{Three-stage training in the real-robot round (bars: share of each data source in the samples).}
  \label{fig:stages}
\end{figure}

\paragraph{Training.}
The real-robot round switches to a world action model, Phoenix-MWA \citep{anyverse2026phoenix}, which in preliminary tests on the same robot platform succeeded more often than $\pi_{0.5}$ fine-tuned on real robot data and than InternW0-$\Delta$ \citep{miao2026internw0} and OpenWAM \citep{wang2026openwam}. It pairs a Wan2.2-5B video expert \citep{wan2025wan} with a 1B action expert (32-step chunks); we add a soft prompt for our robot and map its 14 joints into the model's action slots; each action is the next state in absolute joint angles. Training starts from the released pre-trained weights, keeps the model's flow-matching objectives on video and actions, and moves the training distribution toward the target in three stages (Figure~\ref{fig:stages}): ten-task pre-training on aligned synthetic data builds a shared prior; ten-task co-training with real robot data \citep{maddukuri2025sim} enables transfer across tasks; per-task fine-tuning keeps the shared prior without interference between tasks. All stages use a global batch of 256 and a cosine LR from $5\times 10^{-5}$, on 16 A100 GPUs (8 per task in stage 3). Because each action is the next state, the model could predict actions largely by extrapolating the joint state; we therefore randomly drop the state input for a fraction of the real-robot training samples, so that the configuration must be inferred from the images.

\paragraph{Deployment.}
In the final round (20 trials per task at 10\,Hz, 1,000-step limit), joint targets are sent one per step without interpolation and inference is serial (5 denoising steps, 20 of 32 predicted steps executed). Arm chunks are smoothed by LiPo \citep{son2025lipo} minimum-jerk optimization, which lowers direction reversals from 0.58 to 0.18 per joint per second. Failure modes remaining after training are handled online by observation-only rules, which the protocol permits: a per-step clamp (0.3\,rad), gripper squeeze thresholds, and a brief blanking of the top camera when the arm stalls. The squeeze rule is needed because the learned gripper command equals the object width, where the grip force is close to zero. Code and weights are linked under the title: branch \texttt{sim} (\texttt{4076222}) is the simulation-round and \texttt{real} (\texttt{d538dd0}) the real-robot submission; commands are in the READMEs.

\section{Evaluation and Results}
\label{sec:results}
\paragraph{Simulation protocol.}
The policies are evaluated in EmbodiChain (camera images 480$\times$640, resized to $224\times 224$). The score is $0.75\,\text{SR} + 0.20\,\text{AE} + 0.05\,\text{IE}$ (success rate, action efficiency, inference efficiency). We report two protocols: (1) the \emph{official held-out evaluation}, run by the organizers on the submitted weights over 100 episodes per task with unpublished randomization; (2) our \emph{internal evaluation}, the organizers' script on the public \texttt{random} configuration (five sets of 100 episodes per task on an RTX PRO 6000, ten sets for the pipette). Candidates are compared with the incumbent as in step (v) of the loop, and the selected policy is evaluated on unused seeds. Single runs are noisy: on \texttt{sample\_loading}, rerunning one checkpoint on the same seeds changed the outcome in 36 of 100 episodes, and across three GPU types one checkpoint achieved 47\%, 57\% and 62--65\%.

\setlength{\textfloatsep}{12pt plus 2pt minus 2pt}\setlength{\floatsep}{8pt plus 2pt minus 2pt}
\paragraph{Simulation results.}
Our entry ranked first in the official held-out evaluation with a score of 69.3 and a mean success rate of 80.8\% (Table~\ref{tab:results}); the next three teams scored 57.7, 56.2 and 53.5. Our policies had the highest official success rate on six of the ten tasks; the three tasks with closed-loop experts are not among them (Gap 2). Internally, the submitted policies reach 93.8\% mean success (baseline 48.4\%: one $\pi_{0.5}$ per task fine-tuned on the organizers' data only). Official success is below internal success by 6.3 points on average for the other seven tasks with widened data, by 30.4 and 29.1 points for the two tasks without it, and by 27.0 points for \texttt{sample\_loading} despite its 1,060 widened trajectories.\looseness=-1

\paragraph{Real-robot results.}
In the organizers' final (20 trials per task, five settings), our entry ranked first with 156 successes in 200 trials (78.0\%, score 58.5, Table~\ref{tab:results}). In the videos, 34 of the 44 failures come at the last fine contact after the objects are reached: parts not joined (all 14 on \texttt{item\_assembly}), a tube not seated (5), or a drawer handle (6), mixer switch (5) or pipette button (4) not actuated. The other ten knock over or misplace objects (5), take a blue marker for the target (2), never pour (2) or are stopped after 1.8\,s. All 23 trials at the 1,000-step limit repeat one attempt or hold still.\looseness=-1

\begin{table}[t]
  \centering
  \caption{Per-task results of both rounds; steps and time per step are the organizers' per-task means.}
  \label{tab:results}
  \footnotesize
  \setlength{\tabcolsep}{3.4pt}
  \begin{tabular}{@{}lrrrrrrrr@{}}
    \toprule
    & \multicolumn{2}{c}{Internal (public config.)} & \multicolumn{4}{c}{Official held-out simulation} & \multicolumn{2}{c}{Official real-robot final} \\
    \cmidrule(lr){2-3}\cmidrule(lr){4-7}\cmidrule(l){8-9}
    Task & Succ./trials & Succ. (\%) & Succ./trials & Succ. (\%) & Steps & Time (ms) & Succ./trials & Succ. (\%) \\
    \midrule
    Table rearrangement & 484 / 500 & 96.8 & 79 / 100 & 79.0 & 191.7 & 219.5 & 19 / 20 & 95.0 \\
    Click-bell & 500 / 500 & 100.0 & 100 / 100 & 100.0 & 53.7 & 232.0 & 18 / 20 & 90.0 \\
    Water pouring & 493 / 500 & 98.6 & 94 / 100 & 94.0 & 205.3 & 256.5 & 15 / 20 & 75.0 \\
    Handle basket & 478 / 500 & 95.6 & 91 / 100 & 91.0 & 353.0 & 153.0 & 19 / 20 & 95.0 \\
    Items hand-over & 478 / 500 & 95.6 & 90 / 100 & 90.0 & 265.0 & 183.7 & 20 / 20 & 100.0 \\
    Drawer open-and-place & 485 / 500 & 97.0 & 91 / 100 & 91.0 & 393.3 & 190.1 & 14 / 20 & 70.0 \\
    Mixer operating & 486 / 500 & 97.2 & 92 / 100 & 92.0 & 269.0 & 182.1 & 15 / 20 & 75.0 \\
    Item assembly & 497 / 500 & 99.4 & 69 / 100 & 69.0 & 317.3 & 191.7 & 6 / 20 & 30.0 \\
    Manipulate pipette & 931 / 1000 & 93.1 & 64 / 100 & 64.0 & 577.2 & 126.1 & 15 / 20 & 75.0 \\
    Sample loading & 325 / 500 & 65.0 & 38 / 100 & 38.0 & 461.4 & 124.6 & 15 / 20 & 75.0 \\
    \midrule
    Mean / Total & 5157 / 5500 & 93.8 & 808 / 1000 & 80.8 & 308.7 & 185.9 & 156 / 200 & 78.0 \\
    \bottomrule
  \end{tabular}
\end{table}

\begin{table}[t]
  \centering
  \caption{Wrist-camera parameters versus policy success in simulation (20 paired trials).}
  \label{tab:wrist}
  \footnotesize
  \setlength{\tabcolsep}{4.5pt}
  \begin{tabular}{@{}lllccc@{}}
    \toprule
    Wrist mount pose & Intrinsics & Bracket mesh & Items hand-over & Handle basket & Click-bell \\
    \midrule
    Simulated (12\,cm, 32$^\circ$) & Simulated & None     & 20 / 20 (100\%) & 15 / 20 (75\%) & 20 / 20 (100\%) \\
    Simulated (12\,cm, 32$^\circ$) & Real kit  & None     & 20 / 20 (100\%) & 19 / 20 (95\%) & 20 / 20 (100\%) \\
    Real kit (7.2\,cm, 20$^\circ$) & Simulated & None     & 1 / 20 (5\%)    & 11 / 20 (55\%) & 20 / 20 (100\%) \\
    Real kit (7.2\,cm, 20$^\circ$) & Real kit  & None     & 1 / 20 (5\%)    & 9 / 20 (45\%)  & 20 / 20 (100\%) \\
    Real kit (7.2\,cm, 20$^\circ$) & Real kit  & Rendered & 1 / 20 (5\%)    & 8 / 20 (40\%)  & 20 / 20 (100\%) \\
    \bottomrule
  \end{tabular}
\end{table}

\section{Ablations and Failure Analysis}
\label{sec:ablation}
\begin{figure}[t]
  \centering
  \includegraphics[width=0.64\textwidth]{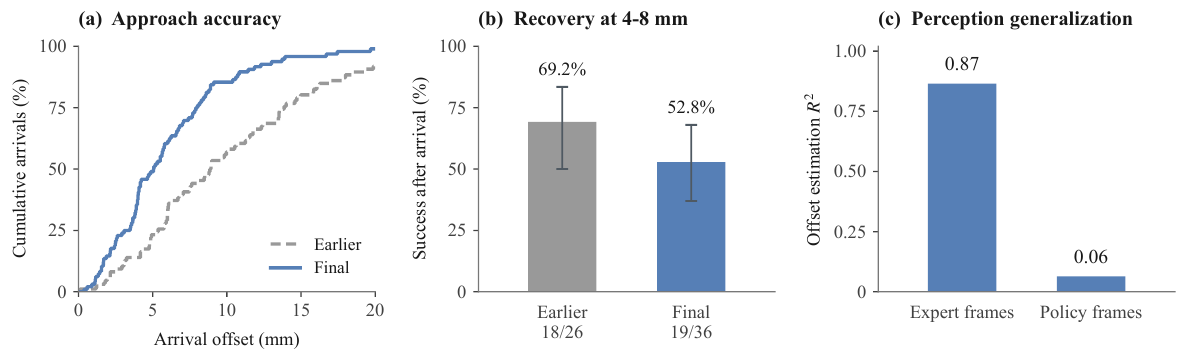}
  \caption{Diagnostics on \texttt{sample\_loading}. (a) Arrival offsets of an earlier (v2) and the final (v5) policy on the same 100 seeds (RTX 4090; 34 and 61 successes). (b) Seating rate among episodes arriving at 4--8\,mm (95\% Wilson intervals). (c) An offset estimator trained on expert frames, on held-out expert episodes and on policy rollouts.}
  \label{fig:diag}
\end{figure}

\paragraph{Gap 1: scene ranges.}
We compare the pre-widening baselines with the submitted policies on seven widened tasks (Figure~\ref{fig:overview}, P1; \texttt{sample\_loading} is analyzed under Gap~3), using 100 paired episodes per task and range on A100 GPUs. Mean success rises from 91.9\% to 95.6\% under the public ranges, from 70.0\% to 87.0\% at $1.3\times$, and from 46.7\% to 77.1\% at $1.6\times$ (gains of 19--42 points per task, McNemar $p < 10^{-4}$ on all tasks); no task declines under the public ranges. It also includes further training and other data changes, so it is not a single-factor ablation.

\paragraph{Gap 2: expert execution.}
The closed-loop experts raise demonstration yield (Section~2), but their effect on the learned policies has not been isolated, so expert completion and held-out policy success have to be evaluated separately. Timing and execution settings matter as well: on \texttt{items\_handover}, all 78 failures of an earlier policy reached the 350-step limit, and shortening free-space motions cut expert trajectories from 298 to 247 steps; on \texttt{drawer\_open\_place}, one policy succeeds in 99/100 episodes at $h=50$ versus 52/100 at $h=30$.

\paragraph{Gap 3: precision on Sample loading.}
Drop tests give a tolerance of about 4\,mm (the tube seats in $72/75$ drops at $\le$3\,mm and in $4/72$ at $\ge$5\,mm). Over four turns of the flywheel, success progressed: v1 (18.3\%, base data) $\rightarrow$ v2 (27.0\%, closed-loop expert) $\rightarrow$ v3 (31.0\%, unmasked deviations) $\rightarrow$ v4 (46.0\%, masked deviations, $k=10$) $\rightarrow$ v5 (65.0\%, grasp 5.4\,mm deeper plus offsets). On 100 paired seeds (v2--v5), the median arrival offset fell from 7.5\,mm to 4.4\,mm and arrivals within 4\,mm rose from 8 to 45 (paired successes 46:8, McNemar $p < 10^{-6}$). These revisions improve approach accuracy (Figure~\ref{fig:diag}a); at comparable 4--8\,mm arrival offsets recovery did not improve significantly (18/26 vs.\ 19/36 seated in a repeat of v2 and v5 on an RTX 4090, Figure~\ref{fig:diag}b).

After the deadline we tested whether offset estimation generalizes to policy images: an estimator trained on expert frames reaches $R^2 = 0.87$ on held-out expert episodes but 0.06 on policy rollouts (Figure~\ref{fig:diag}c; median error 4.1\,mm, about the tolerance). A residual corrector on the frozen policy, guided by an estimator trained on policy rollouts, raises success from 55.7\% to 74.0\% over 300 paired episodes ($p < 10^{-6}$); it was not submitted and does not isolate perception from control.

\paragraph{Gap 4: wrist-camera mount.}
We set the real camera parameters in the simulator (Table~\ref{tab:wrist}). Moving only the wrist cameras from the simulator default (12\,cm, 32$^\circ$) to the real mount (7.2\,cm, 20$^\circ$) lowers \texttt{items\_handover} from 20/20 to 1/20 and \texttt{handle\_basket} from 15/20 to 11/20. Intrinsics and bracket meshes change little. In a twin simulation with the complete real camera layout, nine of the ten policies succeed in 0--6 of 10 episodes, and returning only the wrist cameras to the simulated pose restores 10/10 on eight of them.

\section{Limitations and Conclusion}
\paragraph{Conclusion.}
With one loop for both targets, our entry ranked first in both rounds. Each observation at deployment calls for a check of one layer, the data first.
(1) Success is high under the public ranges but drops under wider ones: check scene coverage first.
(2) The expert fails after a grasp or a hand-over: measure and re-plan there; this adds demonstrations, not necessarily a stronger policy.
(3) The policy's error exceeds the tolerance while the expert's does not: demonstrate corrections sized to the policy's errors, mask the deviation, and assess approach and recovery separately.
(4) Learned corrections do not help: check that the error can be estimated on the policy's own states.
(5) A policy fails when only the wrist cameras move: match the target camera layout before synthesizing data.\looseness=-1

\paragraph{Limitations.}
Data and training recipes often changed together, so the comparisons do not isolate scene widening, deviations or masking. Some diagnostics postdate the simulation round, precision was measured on one task, and real-only, synthetic-only and mixed training were not compared.

\bibliographystyle{plainnat}
\bibliography{references}

\begin{thebibliography}{18}
\providecommand{\natexlab}[1]{#1}
\providecommand{\url}[1]{\texttt{#1}}
\expandafter\ifx\csname urlstyle\endcsname\relax
  \providecommand{\doi}[1]{doi: #1}\else
  \providecommand{\doi}{doi: \begingroup \urlstyle{rm}\Url}\fi

\bibitem[Ankile et~al.(2024)Ankile, Simeonov, Shenfeld, and
  Agrawal]{ankile2024juicer}
Lars Ankile, Anthony Simeonov, Idan Shenfeld, and Pulkit Agrawal.
\newblock {JUICER: Data-efficient imitation learning for robotic assembly}.
\newblock In \emph{Conference on Robot Learning (CoRL)}, 2024.

\bibitem[{Anyverse Dynamics}(2026)]{anyverse2026phoenix}
{Anyverse Dynamics}.
\newblock {Phoenix-MWA: A world action model for physical manipulation}.
\newblock \url{https://github.com/Anyverse-Dynamics/Phoenix-MWA}, 2026.

\bibitem[Hoque et~al.(2024)Hoque, Mandlekar, Garrett, Goldberg, and
  Fox]{hoque2024intervengen}
Ryan Hoque, Ajay Mandlekar, Caelan Garrett, Ken Goldberg, and Dieter Fox.
\newblock {IntervenGen: Interventional data generation for robust and
  data-efficient robot imitation learning}.
\newblock In \emph{Conference on Robot Learning (CoRL)}, 2024.

\bibitem[Jiang et~al.(2025)Jiang, Xie, Lin, Xu, Wan, Mandlekar, Fan, and
  Zhu]{jiang2025dexmimicgen}
Zhenyu Jiang, Yuqi Xie, Kevin Lin, Zhenjia Xu, Weikang Wan, Ajay Mandlekar,
  Linxi Fan, and Yuke Zhu.
\newblock {DexMimicGen: Automated data generation for bimanual dexterous
  manipulation via imitation learning}.
\newblock In \emph{IEEE International Conference on Robotics and Automation
  (ICRA)}, 2025.

\bibitem[Laskey et~al.(2017)Laskey, Lee, Fox, Dragan, and
  Goldberg]{laskey2017dart}
Michael Laskey, Jonathan Lee, Roy Fox, Anca Dragan, and Ken Goldberg.
\newblock {DART: Noise injection for robust imitation learning}.
\newblock In \emph{Conference on Robot Learning (CoRL)}, 2017.

\bibitem[Lin et~al.(2025)Lin, Duan, Fang, Fox, Krishna, Tan, and
  Wen]{lin2025failsafe}
Zijun Lin, Jiafei Duan, Haoquan Fang, Dieter Fox, Ranjay Krishna, Cheston Tan,
  and Bihan Wen.
\newblock {FailSafe: Reasoning and recovery from failures in
  vision-language-action models}.
\newblock \emph{arXiv preprint arXiv:2510.01642}, 2025.

\bibitem[Ma et~al.(2025)Ma, Zhou, Yang, Wang, and Fan]{ma2025running}
Yunchao Ma, Yizhuang Zhou, Yunhuan Yang, Tiancai Wang, and Haoqiang Fan.
\newblock {Running VLAs at real-time speed}.
\newblock \emph{arXiv preprint arXiv:2510.26742}, 2025.

\bibitem[Maddukuri et~al.(2025)Maddukuri, Jiang, Chen,
  et~al.]{maddukuri2025sim}
Abhiram Maddukuri, Zhenyu Jiang, Lawrence~Yunliang Chen, et~al.
\newblock {Sim-and-real co-training: A simple recipe for vision-based robotic
  manipulation}.
\newblock In \emph{Robotics: Science and Systems (RSS)}, 2025.

\bibitem[Mandlekar et~al.(2023)Mandlekar, Nasiriany, Wen, Akinola, Narang, Fan,
  Zhu, and Fox]{mandlekar2023mimicgen}
Ajay Mandlekar, Soroush Nasiriany, Bowen Wen, Iretiayo Akinola, Yashraj Narang,
  Linxi Fan, Yuke Zhu, and Dieter Fox.
\newblock {MimicGen: A data generation system for scalable robot learning using
  human demonstrations}.
\newblock In \emph{Conference on Robot Learning (CoRL)}, 2023.

\bibitem[Miao et~al.(2026)Miao, Li, Fang, et~al.]{miao2026internw0}
Xingyu Miao, Zizun Li, Baole Fang, et~al.
\newblock {InternW0-$\Delta$: A world action model bridging predictive dynamics
  and actions with 20K+ hours of open data}.
\newblock \emph{arXiv preprint arXiv:2609.31394}, 2026.

\bibitem[{Physical Intelligence}(2025{\natexlab{a}})]{pi2025openpi}
{Physical Intelligence}.
\newblock {openpi: Open-source vision-language-action model training and
  inference framework}.
\newblock \emph{https://github.com/Physical-Intelligence/openpi},
  2025{\natexlab{a}}.

\bibitem[{Physical Intelligence}(2025{\natexlab{b}})]{pi2025pi05}
{Physical Intelligence}.
\newblock {$\pi_{0.5}$: A vision-language-action model with open-world
  generalization}.
\newblock \emph{arXiv preprint arXiv:2504.16054}, 2025{\natexlab{b}}.

\bibitem[Ross et~al.(2011)Ross, Gordon, and Bagnell]{ross2011reduction}
St{\'e}phane Ross, Geoffrey~J Gordon, and J~Andrew Bagnell.
\newblock {A reduction of imitation learning and structured prediction to
  no-regret online learning}.
\newblock In \emph{International Conference on Artificial Intelligence and
  Statistics (AISTATS)}, 2011.

\bibitem[Son and Park(2025)]{son2025lipo}
Dongwoo Son and Suhan Park.
\newblock {LiPo: A lightweight post-optimization framework for smoothing action
  chunks generated by learned policies}.
\newblock \emph{arXiv preprint arXiv:2506.05165}, 2025.

\bibitem[Tobin et~al.(2017)Tobin, Fong, Ray, Schneider, Zaremba, and
  Abbeel]{tobin2017domain}
Josh Tobin, Rachel Fong, Alex Ray, Jonas Schneider, Wojciech Zaremba, and
  Pieter Abbeel.
\newblock {Domain randomization for transferring deep neural networks from
  simulation to the real world}.
\newblock In \emph{IEEE/RSJ International Conference on Intelligent Robots and
  Systems (IROS)}, 2017.

\bibitem[{Wan Team}(2025)]{wan2025wan}
{Wan Team}.
\newblock {Wan: Open and advanced large-scale video generative models}.
\newblock \emph{arXiv preprint arXiv:2503.20314}, 2025.

\bibitem[Wang et~al.(2026)Wang, Huang, Li, et~al.]{wang2026openwam}
Yuran Wang, Siqiao Huang, Mingleyang Li, et~al.
\newblock {OpenWAM: An open, modular exploration towards systematic
  world-action model pretraining}.
\newblock \emph{arXiv preprint arXiv:2609.07398}, 2026.

\bibitem[Zhao et~al.(2026)Zhao, Wu, Li, Zhang, Li, Jin, Deng, Guo, Ding, Dong,
  Xue, Gao, Luo, Poupart, Wu, Jia, Zheng, and Liu]{robosynchallenge}
Runyi Zhao, Ruixin Wu, Chengkun Li, Hongrui Zhang, Ang Li, Ruixing Jin, Yueci
  Deng, Yingying Guo, Lihe Ding, Shaocong Dong, Tianfan Xue, Yanjun Gao, Yudong
  Luo, Pascal Poupart, Simo Wu, Kui Jia, Wei-shi Zheng, and Guiliang Liu.
\newblock {{RoboSynChallenge}: Mastering Real-World Dexterity via Generalizing
  Synthesized Manipulation Skills}, 2026.
\newblock URL \url{https://arxiv.org/abs/2608.12416}.
\newblock arXiv:2608.12416 [cs.RO].

\end{thebibliography}

\end{document}